**MATRICA- Human–AI collaboration in literature reviews**

# Matrica: Contribution Provenance in AI-Assisted Literature Reviews

Jingxian Su, Wenli Yang, Byeong Ho Kang

Department of Information and communication techonology , University of Tasmania, Hobart, Australia

jingxian.su@utas.edu.au

## Abstract

Artificial intelligence increasingly supports literature searching, screening, evidence extraction, and synthesis. However, task level evaluations provide limited insight into how researchers exercise judgment across a review. When AI outputs move between search, chat, spreadsheet, and writing tools, the connections among source evidence, model suggestions, and researcher decisions can become difficult to reconstruct. This paper distinguishes evidence provenance, process provenance, and contribution provenance, defining the latter as records of how researchers evaluate, change, or use evidence and AI assistance in producing research outputs. Guided by Design Science Research Methodology, we derive seven design requirements and implement them in Matrica, an open source literature review workflow organised into seven revisable stages connected by shared project state and evidence matrices. Matrica distinguishes AI suggestions from human decisions, supports source inspection and cell verification, and records selected corrections, choices, and justifications in a decision journal. Project snapshots and version checkpoints support recovery, while a separate process review workspace allows recorded artifacts and decisions to be examined and commented on. The contribution is a conceptual distinction and implemented architecture for making consequential human judgment inspectable within AI assisted literature review workflows.

## 1. Introduction

Generative AI is increasingly investigated as a means of assisting systematic review activities, particularly title and abstract screening and structured data extraction [1–3]. Literature reviews nevertheless require a connected sequence of methodological decisions: defining the review scope and eligibility criteria, constructing documented searches, screening records, extracting evidence, appraising studies, and synthesising findings [4, 5]. The volume of published research and the effort required across these activities motivate the investigation of AI assistance within clearly defined roles [6, 7]. The resulting design challenge is to support these activities while preserving the evidence and researcher judgments through which a review is produced.

General purpose chatbots and answer oriented research tools support searching, summarising, analysing, and drafting, while specialist review systems provide structured screening, extraction, and multistage workflows [6, 8–13]. Evaluations of these tools have focused mainly on individual tasks, examining output accuracy, workload reduction, reproduction of completed reviews, and agreement with expert decisions [3, 12, 14–20]. These studies also show that performance depends on retrieval coverage, available source material, task formulation, prompts, models, and evaluation settings. In a review, however, tasks do not operate in isolation including incomplete retrieval constrains screening, screening errors alter the evidence available for extraction, and extraction weaknesses carry forward into synthesis and gap analysis. Task level accuracy therefore provides only a partial account of AI assisted review work, and the connected workflow through which errors propagate also needs to be examined.

A related problem concerns scholarly contribution and accountability. When AI generated outputs move between chat, search, spreadsheet, and writing tools, the connections among source evidence, model suggestions, researcher decisions, and final research artifacts can be lost. A completed review may reveal little about whether the researcher inspected evidence, corrected a suggestion, justified an exclusion, retained uncertainty, or revised an interpretation. Human verification and expert adjudication remain important [21–23], and AI specific reporting guidance calls for disclosure of tools, their roles, and human validation [24]. However, disclosure alone does not show how researcher judgment shaped the review. We use contribution provenance to describe records of how researchers evaluate, change, or use evidence and AI assistance in producing research outputs. Its focus is the substance and consequences of a decision. For example, a researcher who notices that an AI extraction reports the number of enrolled rather than analysed participants, corrects the value, and cites the relevant methods passage has made a judgment that may matter more than hundreds of routine confirmations.

Matrica addresses this problem through an open source workflow that organises literature review work into seven revisable stages connected by shared structured project state. Researchers control the review profile, search criteria, screening decisions, matrix schemas, interpretations, and final research choices, with AI assistance available for selected activities. Evidence matrices connect retained studies to structured analysis, while selected decisions, corrections, and justifications are recorded alongside the resulting research artifacts.

The study addresses the following research question: How can an AI assisted literature review workflow be designed so that the researcher’s consequential judgments remain inspectable across connected review stages?

This paper makes three contributions:

1. It operationalises contribution provenance for AI assisted literature reviews by identifying the decision context needed to examine consequential researcher judgments alongside evidence and process records.

2. It translates this distinction into seven design requirements and a revisable workflow connecting research intent, evidence selection, matrix based analysis, synthesis, and research planning.

3. It implements these requirements in Matrica through structured project state, evidence inspection controls, selected decision records, recovery mechanisms, and process review access.

Together, these contributions provide a design account of how human judgment can be represented and examined within an AI assisted literature review workflow.

# 2. Background and Related Work

## 2.1 Literature Reviews as Structured Research Workflows

Systematic and structured literature reviews are produced through a sequence of interdependent decisions rather than a single act of searching or summarization. Researchers define the review question and eligibility criteria, construct and document search strategies, screen records, extract comparable data, appraise evidence, and synthesise findings [4, 5]. Each stage produces an intermediate research artifact, such as a search strategy, screening record, extraction table, or synthesis, that influences the stages that follow. A literature review workflow should therefore preserve the connections among these artifacts and the decisions through which one stage informs the next.

Evidence matrices provide a practical structure for organizing these relationships. By applying a common set of fields or analytical dimensions across studies, a matrix supports systematic comparison and evidence synthesis [21, 25]. AI can assist by recommending matrix fields and extracting candidate values, but generated entries must remain open to inspection because extraction performance varies across evidence types and research contexts [16, 19]. The matrix is therefore more than a presentation format: it is the point at which source evidence, structured analysis, AI assistance, and researcher judgment are brought together.

Traceable workflow records can also support research reporting. PRISMA 2020 asks authors to report how studies were identified, selected, appraised, and synthesized, including the use of automation tools [26]. The proposed PRISMA-trAIce extension adds more specific reporting items for AI-assisted reviews, including tool identification, the stage and purpose of AI use, human validation, and the distinction between AI and human screening decisions [24]. Software can help capture and export this information, but it cannot by itself establish the methodological validity of a review. For Matrica, the practical implication is that the workflow should preserve reusable records of searches, screening decisions, evidence extraction, and synthesis while leaving methodological responsibility with the researcher.

## 2.2 Capabilities and Limitations of AI Across Review Stages

AI can support different activities across the literature review workflow, but its role and reliability vary by stage. During planning and retrieval, language models can help refine broad topics, expand search terminology, and generate candidate queries [27, 28]. These functions can accelerate exploration, but they do not establish that a search is complete.

Screening and data extraction have received greater attention because they can be represented as comparatively structured tasks. AI can assist with classifying titles and abstracts, prioritizing records, and extracting predefined fields [15, 18, 23, 29, 30]. However, performance varies across datasets, eligibility criteria, evidence types, and model configurations. False exclusions are particularly consequential because they remove studies from all subsequent stages. Extraction is generally more reliable for explicit and consistently reported information than for narrative, contextual, or interpretive fields [16, 19, 31]. For these activities, uncertain cases, unsupported values, and disagreements should remain available for human review.

AI can also assist with evidence organisation, matrix completion, and preliminary synthesis [25, 27, 32]. These activities require comparison across studies and interpretation of incomplete or conflicting findings, and their reliability is less easily represented by a single classification score. The system may generate candidate themes, gaps, or research questions, but the plausibility of such outputs does not establish that they follow from the underlying evidence. Downstream proposals should therefore remain connected to the intermediate evidence and decisions from which they were produced and should be treated as researcher-reviewed outputs rather than established findings.

The general pattern across the literature is not that AI has a uniform capability across the entire review. It is better suited to supporting repetitive and structured activities than to independently resolving methodological or interpretive questions. This distinction motivates a stage-specific model of assistance in Matrica: AI generates candidates, classifications, and draft analyses, while the researcher controls the review criteria, evidence structure, treatment of uncertainty, interpretation, and final research decisions.

## 2.3 Positioning Matrica Among Research AI Systems

Research AI systems already support many of the activities included in Matrica. General-purpose and answer-oriented tools provide document analysis, research discovery, and cited responses, while specialist review systems support screening, extraction, evidence organisation, and multistage review workflows [6, 8–13]. The presence of these functions therefore provides context for Matrica’s design rather than establishing the novelty of its individual capabilities.

Matrica’s design emphasis is contribution provenance: organising selected researcher judgments alongside source evidence, AI suggestions, and evolving review artifacts. Existing research systems provide overlapping workflow and audit functions. The contribution presented here concerns how these records are organised within a connected AI-assisted review workflow and made available for process review.

## 2.4 Human–AI Interaction, Appropriate Reliance, and Contribution

Human–AI interaction research uses appropriate reliance to describe whether people accept useful or correct AI advice while rejecting advice that is incorrect or insufficiently supported [34]. In literature reviews, models and researchers contribute different capabilities. Models can process and organize large document collections, whereas researchers define the review scope, interpret methodological and contextual differences, judge the consequences of uncertainty, and remain accountable for the final conclusions [28, 30, 33]. Human involvement should therefore be understood as part of knowledge production rather than as a final error correction step.

Supporting appropriate reliance requires users to understand the basis and limitations of AI output. Explanations may influence reliance, but their presence does not guarantee that users will accept and reject AI advice appropriately [34]. General human-AI interaction guidance recommends communicating system capabilities, presenting relevant context, supporting correction, and allowing users to reject or modify system actions [35]. In literature-review work, these principles imply that researchers should be able to inspect the evidence and criteria behind important outputs, preserve uncertainty where necessary, and revise or reject AI suggestions without losing the earlier research context.

These requirements also affect how researcher contribution should be understood. Human contribution consists of consequential intellectual and methodological decisions, including defining the analytical scope, selecting relevant evidence, interpreting ambiguity, correcting unsupported claims, and determining which conclusions are justified. Approval, editing, and source inspection can provide records of participation, but their significance depends on the reasoning involved and their consequences for the review.

We distinguish three related forms of provenance. Evidence provenance identifies the source material supporting a value or claim. Process provenance identifies the activities through which that value or claim was produced. Contribution provenance records how the researcher evaluated, changed, or used the evidence and AI assistance.

This distinction draws on PROV-O, which represents entities, activities, agents, attribution, association, and derivation, including qualified relations describing roles and plans [36]. Contribution provenance is proposed here as a domain-specific operational concept for examining researcher judgment in AI-assisted literature reviews. Its contribution concerns which decision context is retained and presented for examination, rather than a new general-purpose provenance relation.

The distinction from an audit trail concerns the interpretation and organisation of records rather than an exclusive recording capability. An audit trail can preserve actions, actors, timestamps, and changes; contribution provenance asks how such records help explain a researcher’s judgment. Relevant context includes the AI suggestion or earlier value, the affected research artifact, available evidence, the researcher’s decision, and a justification where recorded. Matrica assembles selected parts of this context through entity-level records and journal events. It does not establish that other review systems lack equivalent records, nor does it automatically trace every downstream consequence. Its design emphasis is making consequential interventions examinable within the connected review workflow.

The three forms answer complementary questions. Evidence provenance asks what source material is available; process provenance asks how the recorded output was produced; contribution provenance asks how researcher judgment affected it. For example, a matrix-cell correction can retain the previous and revised values, the original AI extraction and available quotation, and the researcher’s stated reason for the change. These records allow the intervention to be examined alongside its evidential context. Section 5.5 presents the implemented schema and a stored entry illustrating this representation.

In Matrica, evidence provenance is represented through source references, retained text, and cell metadata; process provenance through search records, stage outputs, and project snapshots; and contribution provenance through actor-marked screening decisions, selected journal entries, corrections, and human-reviewed judgments. Capturing these records during the workflow preserves context that may be difficult to reconstruct from a final report. Sections 4 and 5 explain how this distinction informs the workflow and implementation.

## 2.5 Summary of the Literature Gap

Existing evidence supports bounded AI assistance for selected review tasks, particularly screening and structured extraction, with performance depending on evidence access, review criteria, prompts, models, thresholds, and adjudication [1, 3, 14, 18, 37]. Alongside task reliability, a connected design problem concerns how evidence, uncertainty, and researcher judgments remain inspectable as outputs move between stages.

This problem motivates Matrica’s integration of evidence provenance, process provenance, and contribution provenance within a matrix-centred workflow. The following sections describe the literature-derived requirements, the design choices through which they are implemented, and the scope of the resulting contribution.

# 3. Research Methodology

## 3.1 Design Science Research and Study Status

The study is guided by Design Science Research Methodology (DSRM), which comprises problem identification and motivation, definition of solution objectives, design and development, demonstration, evaluation, and communication [38]. DSRM provides a structure for relating an identified research problem to explicit objectives and an implemented artifact. In this paper, it organises the derivation of requirements and the design and development of Matrica, including its workflow, state representation, evidence controls, contribution records, and process-review pathway.

Prior studies show that AI reliability varies across literature-review stages and that human verification remains necessary [1, 14-19, 39]. Matrica’s problem identification therefore focused on two related weaknesses. Errors can propagate through connected review activities, while human decisions that identify or correct those errors are often difficult to reconstruct. Three design objectives followed. First, the workflow should preserve structured records of searches, screening decisions, and extracted evidence so that downstream outputs can be inspected. Second, it should distinguish AI suggestions from human decisions and record consequential inspections, corrections, and justifications for later review. Third, it should support recovery when upstream work changes through saved project states and visible warnings on later stages. These objectives translate the identified problems into requirements that can be implemented and evaluated.

This paper reports the first three DSRM activities problem identification, objective definition, and design and development with evidence drawn from the implemented structures described in Sections 4 and 5.

## 3.2 Requirement Derivation

The three design objectives described above were operationalized as seven artifact requirements covering research structure, process traceability, human control, and recovery from change. Table 2 defines each requirement and the corresponding behavior expected from the implemented workflow. These requirements guide the design of Matrica and provide the criteria used later to examine whether the intended mechanisms were implemented.

Table 1. Literature-derived design requirements

| ID | Requirement | Operationalization |
| --- | --- | --- |
| **R1** | Structured intent | Capture the domain, population, focus, method, review type, and user-defined boundaries in a reusable Research Profile. |
| **R2** | Explicit process state | Persist the outputs of seven workflow stages as addressable fields in a shared project snapshot. |
| **R3** | Transparent selection | Expose queries, filters, screening criteria, include/exclude/uncertain states, reasons, and decision actor where implemented. |
| **R4** | Comparable evidence | Organise papers and optional systems using a researcher-controlled matrix schema with cell-level evidence metadata. |
| **R5** | Observable human contribution | Record selected researcher decisions, corrections, justifications, evidence-view events, and assistant-action outcomes, with peer comments available for subsequent process review. |
| **R6** | Recoverable change | Provide undo/redo, autosave, restorable project snapshots, and visible step-level staleness after confirmed back-navigation. |
| **R7** | Evidence-aligned outcomes | Carry structured matrix and synthesis state into gap analysis, final topics, research questions, study design, and export. |

Together, R1–R7 define Matrica as a connected research workflow with explicit evidence structures, researcher control, and recovery mechanisms. R1 and R2 establish reusable intent and process state; R3 and R4 connect selection and analysis to recorded criteria and evidence; R5 makes selected human judgments inspectable; and R6 and R7 support revision and continuity across stages. R5 gives contribution provenance a specific operational role: researcher participation is represented through decisions, corrections, and justifications retained alongside the research artifacts.

# 4. The Implemented Matrica Workflow

## 4.1 Seven-Stage Workflow and Control Pattern

Matrica implements seven ordered but revisable stages: Chat & Define Topic, Matrix Initial, Explore & Search, Select Paper, Matrix Table, Synthesis & Gap, and Final Question. System recommendations and topic–system links are managed within Explore & Search, and synthesis and gap analysis use a shared matrix view. Researchers can supply their own inputs, revise schemas and decisions, and regenerate selected AI-assisted outputs. A separate read-only Review Mode supports browsing the project without editing its research artifacts. In edit mode, confirmed back-navigation marks previously reached downstream stages as outdated while retaining their content. These warnings prompt researchers to reconsider downstream outputs when returning to earlier stages.

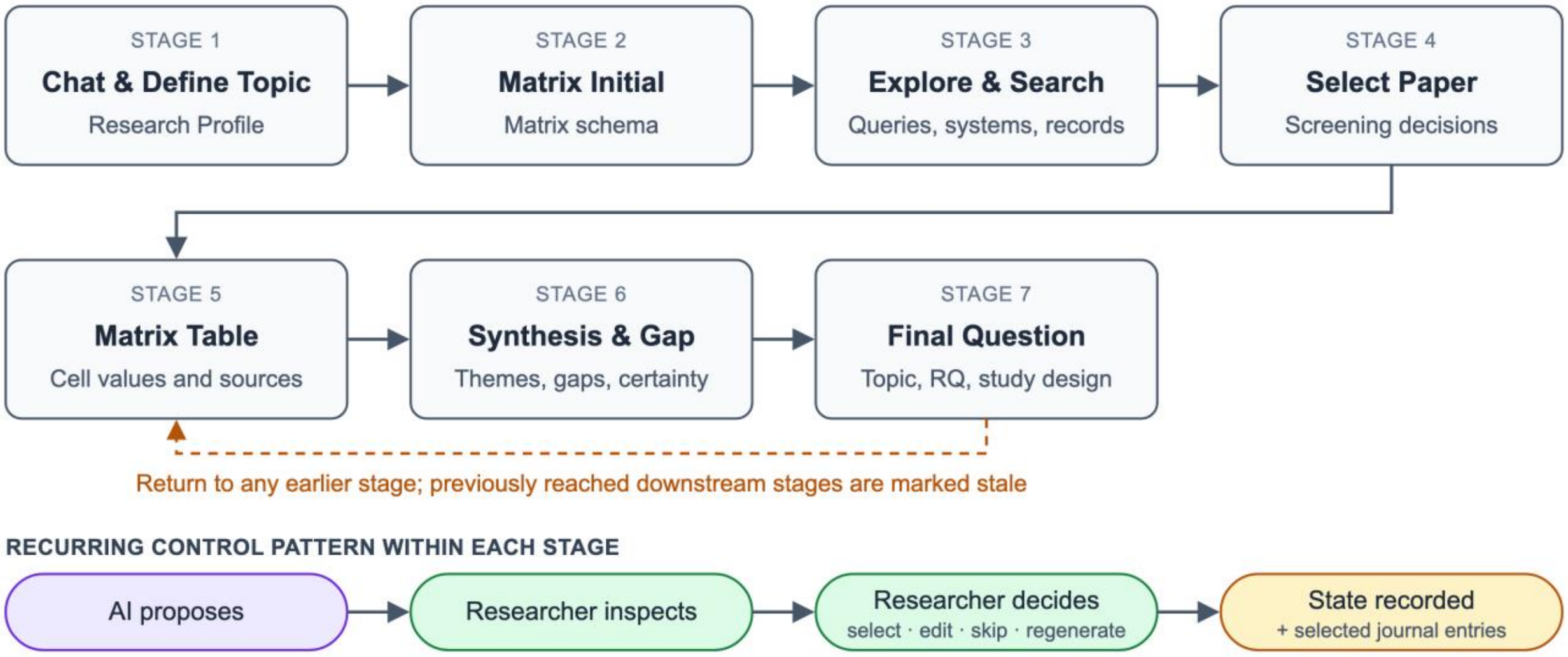

**Figure 1. The seven-stage Matrica workflow. Topics and systems share the search stage; synthesis and gap analysis share the evidence matrix. AI proposes outputs, while researchers select, inspect, revise, and confirm project state.**

Across these stages, Matrica follows a recurring interaction pattern: propose → inspect → decide → record. AI services may generate topics, search queries, classifications, matrix content, synthesis blocks, research gaps, and final research artifacts. The researcher can inspect these outputs and choose to select, edit, skip, replace, or request regeneration. The application then persists the resulting project state and, for selected consequential actions, records an additional journal entry. This interaction pattern maintains a clear distinction between model-generated suggestions and the current research state reviewed and controlled by the user.

## 4.2 Project Initialization

Stage 1 uses a conversational assistant to elicit five canonical fields including domain, population, focus, method, and review type. The fields are stored separately from the chat transcript and passed forward through a serialized research context. The user can edit any field directly. Profile edits create audit entries containing the previous and new values, allowing later review of how the project's framing changed. Figure A1 shows the Research Profile within the persistent workflow shell.

Separating the Research Profile from the conversation gives downstream stages a reusable representation of research intent. The profile captures the domain, population, focus, method, and review type, while more detailed eligibility criteria, dates, languages, and search limits are recorded in the relevant stage-specific structures. Together, these records preserve the framing used to guide later searches and analyses.

Stage 2 asks the researcher to define the analytical structure before evidence extraction. The system recommends literature matrix columns and, when enabled, system comparison columns. The user can add, remove, and regenerate suggestions, provide optional reasons for schema changes, and keep the system matrix disabled when product or platform comparison is irrelevant.

Active columns, recommendations, and column descriptions are retained in project snapshots, while selected schema changes and optional justifications are recorded in the decision journal. The schema therefore represents both the dimensions used to compare evidence and selected researcher judgments about the structure of that comparison. Earlier project states can be recovered through session files and server-backed version checkpoints.

## 4.3 Search and Screening Workflow

Stage 3, Explore & Search, supports topic exploration and optional system selection. The Systems tab presents recommendations with descriptive metadata, AI-origin markers, and selection states. Researchers can select suggestions or add systems manually. Topic–system links retain a relationship strength and rationale, while selected systems can generate searches for evaluations, implementation reports, and documentation and populate the optional system comparison matrix.

Stage 3 distinguishes subjects of comparison from candidate evidence records. Selected systems populate the optional system matrix, while publications and documentation retrieved through system-related searches enter the shared screening pool. Web documentation is labelled as grey literature. System-matrix autofill is separately identified as background-knowledge-based assistance rather than extraction from these retrieved documents.

Search records preserve the latest execution time, applied filters, source-specific query representations, and reported limitations for each query. Imported record sets retain researcher-supplied search context, including the database, search strategy, date, and counts. These records make the search conditions available for later inspection and reporting.

Records can enter through database search, citation searching, file or URL ingestion, RIS/BibTeX import, or web retrieval. DOI and normalised-title matching support deduplication, while reporting distinguishes identification pathways, reported hits, and records actually retrieved. This structure connects evidence selection to the documented search context and supports R3’s requirement for transparent selection.

Stage 4 requires an explicit set of inclusion and exclusion criteria. Default exclusion categories prevent an AI or human exclusion from being recorded without an available reason structure. Papers can be included, excluded, or marked uncertain or pending. The result record stores the status, exclusion criterion, free text screening reason, and whether the current decision was made by AI or a human.

The AI classifier is instructed to use the supplied criteria and can fetch a real abstract when the local record is insufficient. An uncertain AI result is routed into the review list as pending rather than silently excluded. Users can override AI decisions, clear AI made screening decisions while leaving human decisions intact, add notes, and move papers among states. This actor distinction makes the current source of each screening decision visible. The final inclusion set can be inspected together with who made each current decision and the recorded rationale.

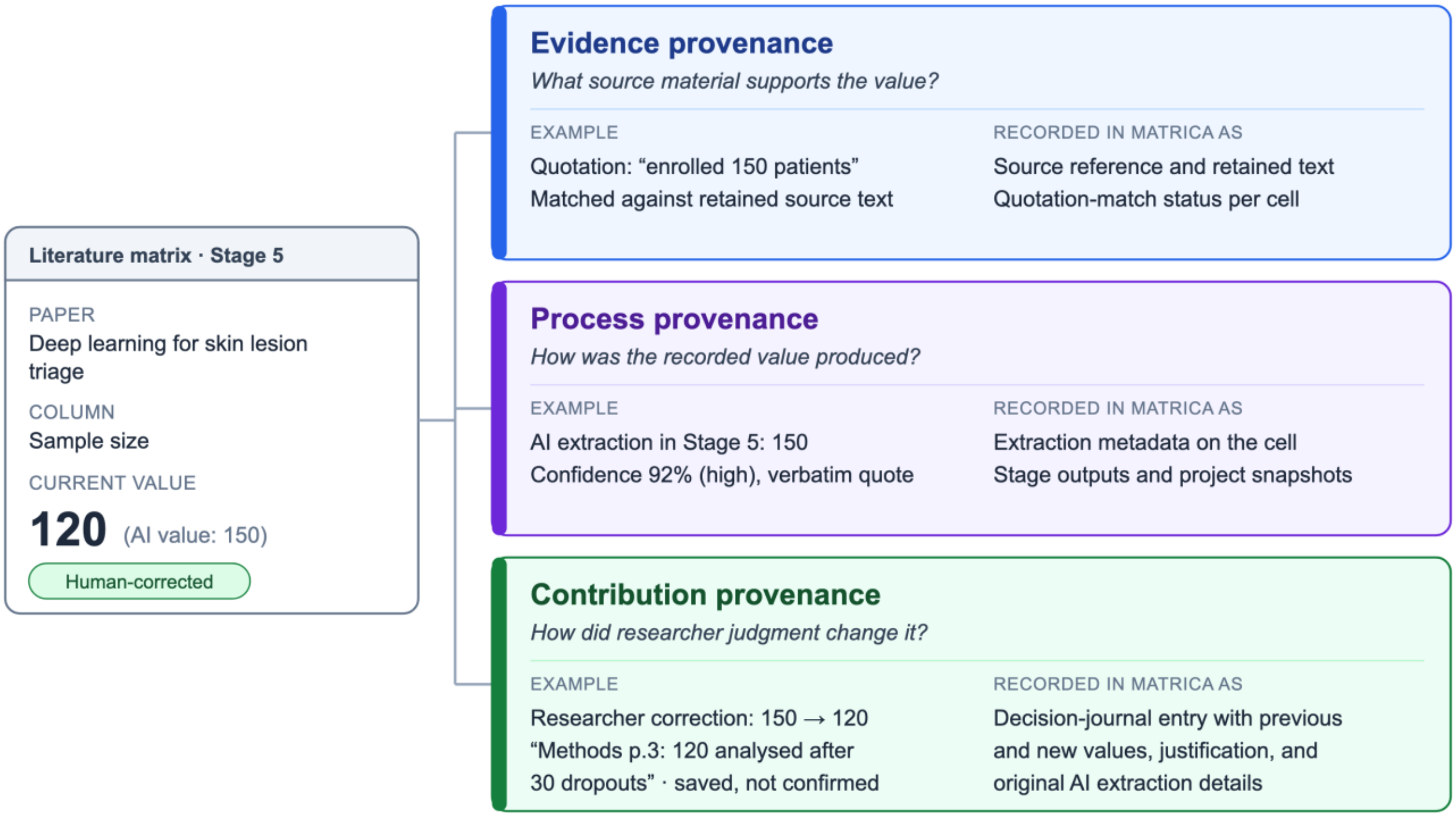

Figure 2. Contribution of observability in Matrica. The record supports reconstruction and evaluation of human involvement but does not convert activity counts into a measure of intellectual quality.

## 4.4 Structured Evidence Analysis

Stage 5 creates literature rows for retained papers and optional system rows for selected tools or platforms using researcher-controlled columns. Literature autofill returns candidate cell values with evidence-type and extraction-method labels, a model-reported confidence score and level, and a source quotation when provided by the model. The quotation can subsequently be checked against the stored abstract or extracted full-text passage. The client stores the quotation in the cell's source reference and retains available full text for subsequent inspection. Cells also record AI origin and human verification state. System-row autofill remains a separate, background-knowledge-based path without a supplied-document quotation.

The matrix interface separates source inspection, explanation, editing, and verification. A source panel checks the stored quotation against retained abstract or full text, highlights a matching passage, and flags missing or unmatched material. Ask AI why provides a supplementary model explanation. Researchers can edit a value, confirm it, or withdraw confirmation as separate actions. When an AI-generated value is changed, the original AI cell is retained and its quotation is removed from the corrected value to avoid attributing the correction to that quotation. Confirmation records a verification timestamp and protects the cell from subsequent autofill. Together, these controls connect available evidence with selected researcher interventions in the matrix.

Researchers may upload PDF or text files or provide a URL or DOI. The backend extracts PDF text, resolves metadata, attempts open-access full-text retrieval, and uses Europe PMC XML as a biomedical fallback. Extracted text can be stored in the project and reused for matrix extraction and study appraisal. Researchers can upload a PDF for an existing matrix paper to provide additional source text; this stores the extracted text rather than archiving the original PDF. The interface distinguishes abstract-only extraction from available full text. Inaccessible or truncated full text limits what can be extracted and appraised.

## 4.5 Evidence Synthesis and Research Planning

Stage 6, Synthesis & Gap, combines themed synthesis and gap analysis above a shared literature and optional system matrix. All columns remain available, while the dimensions selected for the active theme are highlighted and can be changed by the researcher. Themes contain coverage information and editable focus, patterns, unclear, missing, or custom analysis blocks. Researchers can create their own themes, rename or remove themes, and fill empty blocks. User-defined themes are retained when AI themes are regenerated, and returning to the stage does not itself regenerate the synthesis.

The shared matrix makes the analytical dimensions used in a synthesis visible. Coverage indicators describe the distribution of recorded values, while study-appraisal summaries provide additional context for synthesis and gap generation. A separate panel supports draft certainty judgments for theme-associated findings using GRADE or GRADE-CERQual domain structures. Researchers can revise domain judgments or provide a justified override, preserving their decisions alongside the draft assessment.

Researchers can inspect gaps along individual matrix columns and generate or revise an overall gap statement. The workspace presents these analyses alongside the matrix, synthesis, selected systems, and available appraisal summaries. Selected gap-statement revisions retain the earlier text, revised text, and an optional justification in the decision journal. This makes changes to the interpretation available for subsequent process review.

Sparse evidence requires interpretation, it may reflect a knowledge gap, incomplete retrieval, an unsuitable schema, or inaccessible full text. Stage 7 uses the recorded evidence and synthesis context to generate candidate topics and research questions. Researchers select a study design, edit the proposed paper structure, and may request sample subsection prose. These outputs support research planning and drafting; they do not represent results of a completed study.

Keeping upstream artifacts alongside final research choices allows a reviewer to inspect the available context for those choices. Contribution provenance is represented by the researcher’s recorded selections and revisions within that context, while evidence and process records show the material and intermediate outputs available when the choices were made.

## 4.6 Human Contribution Model

Matrica represents contribution provenance at points where researcher judgment can change the course or interpretation of a review. These include revisions to the Research Profile and matrix schema, screening overrides, cell corrections, appraisal judgments, gap-statement revisions, and final research choices. AI-origin markers and decision-actor fields distinguish generated suggestions from recorded human decisions. Selected journal entries retain entity references, timestamps, and justifications where available.

Confirmation and recovery controls support this model. Structured assistant actions require an explicit Apply or Skip decision, while source inspection, editing, and cell verification remain separate operations. Snapshots, checkpoints, and undo/redo allow researchers to revisit earlier states. A separate process-review workspace permits comments on recorded decisions and artifacts while preserving the owner’s research choices.

The design connects participation records to the research context in which they occurred. A correction can be examined alongside the original suggestion and available evidence, and a gap revision alongside the matrix and synthesis. Contribution provenance therefore supports examination of consequential judgments rather than treating the number of recorded actions as a measure of intellectual quality.

# 5. System Architecture and Implementation

## 5.1 Runtime and Deployment Architecture

Matrica uses a browser client and an API service deployed through Docker Compose. A React and TypeScript frontend is served through Nginx, which also proxies requests to a FastAPI backend. Pydantic models define request and response structures, asynchronous HTTP calls connect external scholarly services, and the OpenAI Responses API supports model-assisted stages. Model configuration and API credentials are managed on the server.

The client supports browser-local persistence and server-backed project storage. The interface distinguishes server-backed saving, browser-only saving, and save failure. Server-backed projects support checkpoints and process-review access, while downloadable session files provide an additional recovery path.

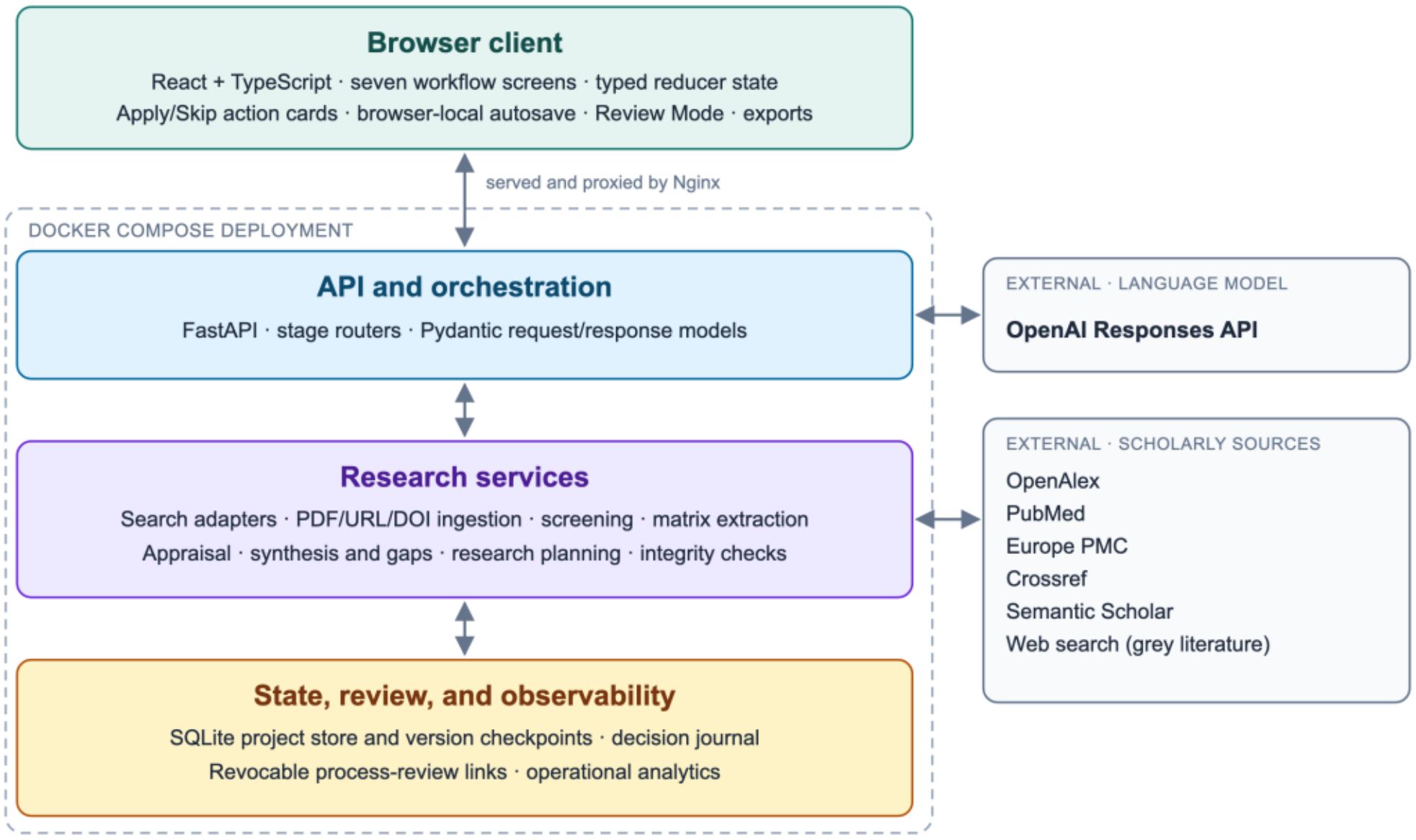

Figure 3. Implemented Matrica runtime architecture and data flows.

## 5.2 Frontend State and Interaction Architecture

Seven workflow screens share a common state provider. Typed project state represents the Research Profile, schemas, systems and topic links, search records, screening decisions, matrices, retained source text, appraisals, synthesis, gaps, final choices, and decision journal. Reducer actions express discrete changes to this state, providing defined points at which selected changes can be recorded.

Assistant actions are restricted to an explicitly permitted catalog. Proposed actions are validated for required payload fields and references to existing project entities before dispatch. Broad operations such as clearing all results, creating a new session, or restoring arbitrary state are excluded from the assistant catalog.

Each proposed action is presented with Apply and Skip controls, and its status is retained as pending, applied, skipped, or failed. Conversational output and project mutation therefore follow separate paths: the researcher decides whether a proposed action changes the recorded research state.

## 5.3 Backend Research Services

Backend services cover research framing, topic and system exploration, query generation, retrieval, ingestion, screening, matrix extraction, appraisal, synthesis, gap analysis, research planning, project storage, and process review. Structured request and response models support validation and task-specific parsing of model outputs. Publication-integrity and draft certainty services provide additional evidence-review support.

Scholarly retrieval uses adapters for OpenAlex, PubMed, Europe PMC, Crossref, and Semantic Scholar. A separate web-search route returns labelled grey-literature records. Adapters retain source-specific queries, supported filters, counts, and limitations. File, URL, and DOI ingestion, together with open-access retrieval, provide source text for extraction and inspection.

Screening services return a proposed status, rationale, and criterion identifier. Literature extraction can return candidate values with quotations and extraction metadata; system-matrix autofill uses model background knowledge. Appraisal and certainty services produce draft judgments for researcher review. Synthesis and planning services receive structured project context, connecting generation to recorded workflow artifacts rather than chat history alone.

## 5.4 Persistence, Recovery, and Staleness

SessionSnapshot serialises workflow state, the decision journal, retained source text, search metadata, and appraisal records. Autosave writes to browser storage and attempts to update the project snapshot in SQLite. Server checkpoints preserve earlier project states, while downloadable JSON sessions can be re-imported for recovery. Undo/redo supports changes within the active session.

In edit mode, confirmed back navigation marks previously reached downstream stages as stale while retaining their content. Entering a stage clears its marker. Read-only Review Mode suppresses warnings without clearing stored markers. This implements a stage-level reconsideration mechanism alongside snapshot recovery.

## 5.5 Decision Journal and Human-Contribution Instrumentation

Contribution provenance is represented through decision-journal entries and associated project entities. The journal uses four event categories: user actions, decisions with justifications, evidence or explanation views, and automated checks. Each entry records an identifier, workflow stage, action description, entity reference, display label, and creation timestamp. Optional fields retain a justification, previous value, new value, and additional details. Table 4 summarises the implemented entry structure.

Entity references use the combination of entityType and entityId. A paper event references the paper identifier. For an individual matrix-cell event, entityId combines the row identifier and column name as <rowId>:<column>; the action description identifies the literature or system matrix. These are application-level references rather than database foreign keys. Related paper metadata, matrix values, and source material remain in the project snapshot.

Table 2. Implemented decision-journal entry schema.

| Field | Type | Required | Meaning |
| --- | --- | --- | --- |
| **id** | string | Yes | Identifier of the journal entry |
| **kind** | string enum | Yes | justification, ai_explanation_view, user_action, or automated_check |
| **step** | number | Yes | Workflow stage associated with the event |
| **action** | string | Yes | Human-readable description of the recorded action |
| **entityType** | string enum | Yes | Type of the referenced project entity |
| **entityId** | string | Yes | Entity identifier or action-specific composite reference |
| **entityLabel** | string | Yes | Human-readable label of the referenced artifact |
| **justification** | string | No | Recorded decision or edit explanation |
| **previousValue** | string | No | Value before a recorded change |
| **newValue** | string | No | Value after a recorded change |
| **details** | string | No | Additional context, such as AI extraction information |
| **createdAt** | string | Yes | Creation timestamp generated in ISO 8601 format |

The entityType enumeration comprises profile, query, search_filter, matrix_column, matrix_cell, system, screening_protocol, synthesis, theme, gap_statement, topic, paper, research_question, study_design, final_topic, and quality_appraisal.

Matrix-cell corrections record the previous and revised values. Where available, the details field retains the original AI extraction, model-reported confidence, extraction method, and supporting quotation. An optional justification records the researcher’s edit explanation and source reference. Saving a correction and confirming a cell are separate actions, so a recorded revision does not necessarily indicate completed verification.

Listing 1 reproduces a stored journal entry from a local project snapshot. It records a sample-size revision from 150 to 120, together with the stated reason and original AI extraction context. The entry illustrates the implemented record structure; it does not establish that the underlying study data or correction has been independently validated.

Listing 1. Stored journal entry for an unconfirmed literature-matrix correction.

```
{
  "id": "audit-1790731279192-a3a21846",
  "kind": "justification",
```

```
  "createdAt": "2026-09-30T01:21:19.192Z",
  "step": 5,
  "justification": "Reason: Partly disagree with the AI\nReference / source: Methods p.3: 120 analysed after 30 dropouts",
  "action": "Corrected literature matrix cell (saved, not confirmed)",
  "entityType": "matrix_cell",
  "entityId": "p1:Sample size",
  "entityLabel": "Deep learning for skin lesion triage — Sample size",
  "previousValue": "150",
  "newValue": "120",
  "details": "AI extraction: 150\nConfidence: 92% (high) · quoted verbatim\nSupporting quote: \"enrolled 150 patients\""
}
```

The reference p1:Sample size identifies the affected literature-matrix cell. The previous and new values expose the recorded change, while the justification records the researcher’s stated distinction between enrolled and analysed samples. The details field preserves the AI extraction context. The action description indicates that the revision was saved without confirmation.

Screening records use a different representation. Paper entities retain the current status, decision actor, rationale, exclusion criterion, and uncertainty state. Selected human inclusion and exclusion actions produce journal entries, but these entries do not automatically preserve the preceding AI verdict and rationale. The implementation therefore supports examination of selected interventions without providing a uniform, self-contained history of every decision.

## 5.6 Peer Review, Analytics, and Export

Peer-review access is provided through revocable token-based links to a separate process-review workspace. The workspace presents recorded artifacts and decision-journal entries across the seven stages. Reviewers can comment on stage outputs, recorded actions, and individual journal entries, and submit their review without changing the owner’s research artifacts. The owner can inspect the submitted comments through the peer-review interface.

Operational analytics record instrumented API calls, durations, status codes, and client navigation events. Dashboard views summarise workflow progression, timing, and regeneration. These facilities support operational inspection and their records are not used as evidence of research outcomes in this paper.

Export supports Word reports, browser-generated PDF, bibliographic formats, matrix CSV, PRISMA-oriented flow CSV, executed-search-strategy CSV, risk-of-bias CSV, and re-importable JSON sessions. Reports carry structured research artifacts and available search, appraisal, publication-integrity, and certainty records. Search exports retain source-specific execution details and imported search context, while unverified matrix values are identified where recorded. Researchers review these outputs before using them in methodological reporting.

## 5.7 Mapping Requirements to Implementation

Table 3 connects the seven design requirements to the structures and controls described in Sections 4 and 5. The mapping identifies where each requirement is represented in the implementation and which records are available for inspection. It describes implementation coverage rather than effects on review quality or researcher behaviour.

Table 3. Mapping design requirements to implemented mechanisms and inspectable records.

| Requirement | Implemented mechanism | Inspectable record |
| --- | --- | --- |
| R1 Structured intent | Editable Research Profile reused across stages | Profile fields and selected revision entries |
| R2 Explicit process state | Shared typed state and serialised project snapshots | Stage outputs and saved project states |
| R3 Transparent selection | Executed-search records and criterion-based, actor-marked screening | Queries, filters, source limitations, screening states, actors, and reasons |
| R4 Comparable evidence | Researcher-controlled matrices and literature-cell source inspection | Schemas, cell values, available quotations, and extraction metadata |
| R5 Observable human contribution | Decision journal and selected entity-level intervention records | Corrections, choices, optional justifications, verification records, and assistant-action status |
| R6 Recoverable change | Undo/redo, autosave, checkpoints, session files, and stale markers | Recoverable snapshots, save status, and stage-level warnings |
| R7 Evidence-aligned outcomes | Structured matrix and synthesis context supplied to downstream services | Gap statements, final choices, planning artifacts, and exports |

# 6. Discussion

## 6.1 Design Outcomes

The design process produced seven requirements and an implemented seven-stage workflow organised around evidence provenance, process provenance, and contribution provenance. Evidence references and matrix metadata make available source material inspectable; search records and snapshots preserve workflow context; and selected decisions, corrections, and justifications represent researcher interventions. Table 3 identifies the implementation associated with each requirement. The resulting design contribution is a connected architecture in which researcher judgment can be examined alongside the evidence and intermediate artifacts it affects.

## 6.2 From Avoiding AI to Governing Its Use

The increasing use of AI in literature reviews changes the design question from whether AI should be used to how its use should be governed. This does not imply mandatory adoption. It requires researchers to disclose the role and limitations of AI assistance, define where human judgment remains necessary, and provide enough process information for readers and reviewers to understand how the research outputs were produced.

Governance also requires a deliberate division of work between the model and the researcher. Models may assist with high volume activities such as retrieval, classification, extraction, and drafting, while researchers remain responsible for scope, eligibility criteria, uncertainty, interpretation, and final claims. Matrica represents this division through structured project state and selected interaction records, allowing reviewers to examine which activities were automated and where human judgment shaped the review. The purpose is not to count how often a person interacts with the system, but to make responsibility and substantive contributions visible.

## 6.3 Human Contribution Is More Than Approval

Human involvement becomes difficult to interpret when it is represented only as approval. Contribution provenance broadens the visible role to include framing, schema design, evidence selection, uncertainty handling, correction, and interpretation. Matrica retains selected records of these interventions alongside the relevant research artifacts, allowing a process reviewer to examine the available reasoning and context.

The significance of an intervention depends on its methodological consequences. A single justified correction of a misextracted outcome or sample size may contribute more than hundreds of routine confirmations. Conversely, frequent editing may reflect careful analysis, confusion, or unnecessary friction. Recorded activity therefore needs to be interpreted through the decision made, the evidence available, the justification given, and the resulting change to the review. Contribution provenance provides material for that interpretation without reducing intellectual contribution to an activity score.

## 6.4 Reliability, Control Cost, and Appropriate Reliance

Explicit records, confirmation controls, and requests for justification introduce interaction cost. Their design rationale is to support consequential decisions rather than require confirmation of every routine action. In Matrica, screening criteria support inclusion and exclusion, source panels support examination of extracted values, and revision records preserve changes to interpretations. These controls are designed to direct researcher attention to decisions where accepting or changing an AI output can affect later stages.

Appropriate reliance also requires distinct cues to have distinct meanings. An uncertain screening result calls for adjudication; a matched quotation supports source inspection; a verification state records human confirmation; and a stale marker signals that downstream content should be reconsidered. Keeping these meanings separate helps researchers understand what each control records and which judgment remains theirs.

### 6.5 Implications for Research AI

Three design implications follow. First, research AI workflows should represent consequential researcher judgments alongside generated outputs. Second, evidence provenance, process provenance, and contribution provenance should be distinguished because source support, production history, and human judgment answer different questions. Third, records should remain connected to the artifacts they concern, so that a correction, exclusion, or interpretation can be examined in context rather than as an isolated event.

These implications also support research reporting. Relevant records include evidence sources, search dates and filters, model and product information, decision rules, stages of AI use, human adjudication, missingness, and consequential corrections [24, 26]. Matrica captures selected parts of this information during the workflow, giving researchers material to draw on when preparing a methodological account.

## 7. Limitations and Ethical Considerations

This paper presents a design and implementation account. It does not establish improved review accuracy, usability, appropriate reliance, or the quality of researcher judgment. Interface illustrations document selected controls and project states rather than outcomes of completed reviews.

Evidence provenance remains partial. Quotation matching establishes textual occurrence, not whether a passage supports the coded interpretation. System-matrix autofill uses model background knowledge, and Ask AI why generates a supplementary explanation. The cell model does not provide a complete immutable chain of source versions, passage locations, retrieval times, model and prompt versions, and transformations. Checkpoints support recovery rather than permanent archival provenance.

Process and contribution records are also selective. Decisions are represented across entity fields, journal events, and assistant-action status, and not every action or change is recorded. Search records retain the latest execution rather than an append-only history, and duplicate merges lack complete user-visible lineage. Stale markers operate at stage level rather than tracking every dependency; clearing a marker does not establish that downstream content has been revalidated. Operational analytics also require reconciliation of API-stage mappings and historical numbering before stage-based interpretation.
Coverage differs across action types: matrix-cell corrections can retain previous and revised values together with AI extraction context, whereas screening inclusion and exclusion entries do not automatically preserve the preceding AI decision. Evidence references and edit explanations are partly stored as text rather than as versioned, structured links.

Retrieval and source access remain dependent on external services. Databases differ in query semantics, metadata coverage, supported filters, and reported hit counts. Grey literature is labelled separately, while full-text retrieval and PDF extraction may be incomplete. Publication-integrity checks depend on available Crossref records; an unresolved lookup does not establish the absence of a notice.

Model-generated values and interpretations depend on the provider, model version, prompt, context, and safety behaviour. Model-reported confidence is not a calibrated probability, and refusals or missing outputs may be nonrandom [31]. Draft appraisal and certainty judgments require methodological review. Schema-first matrices may also direct attention towards predefined dimensions and obscure emergent concepts, while synthesis and gap proposals inherit weaknesses in retrieval, screening, and extraction.

Contribution provenance makes selected judgments available for examination, but neither event counts nor confirmation records establish intellectual quality. Logging must also balance accountability with privacy. Projects may contain unpublished research plans, sensitive source material, copyrighted text, and behavioural records. Researchers need clear information about what is transmitted to external services, retained in project storage, or exposed through reviewer links and exports. Review tokens are bearer credentials and require appropriate protection, scope, and revocation.

Human control depends on access to evidence, authority to disagree, and sufficient opportunity to exercise judgment. The workflow provides controls and records through which that judgment can be expressed and examined; their presence alone does not ensure critical engagement or justified conclusions.

# 8. Conclusion

AI-assisted literature reviews require connections among source evidence, generated outputs, researcher decisions, and final research claims. When these connections are fragmented, the researcher’s substantive contribution becomes difficult to examine. This paper addresses that problem through contribution provenance: records of how researchers evaluate, change, or use evidence and AI assistance in producing research outputs.

Matrica implements this concept within a seven-stage, matrix-centred workflow. Shared project state connects research framing, retrieval, screening, evidence analysis, synthesis, gap development, and research planning. Source-inspection controls, actor-marked decisions, selected corrections and justifications, recoverable snapshots, and process-review access make different aspects of the workflow inspectable.

The contribution is a conceptual distinction, a set of literature-derived design requirements, and an implemented architecture for recording consequential human judgment. Together, they show how contribution provenance can be represented alongside evidence and process records within an AI-assisted research workflow.

# Software and Data Availability

The Matrica source code is publicly available in the repository cited in [40].

# Appendix A. Matrica Interface and Workflow

This appendix illustrates selected interface controls corresponding to the workflow described in Section 4 and the implementation mechanisms described in Section 5. The screenshots are illustrative project views captured from the Matrica interface; they document how researchers move through the structured workflow and inspect or revise AI-assisted outputs. These views complement the descriptions of the recorded artifacts and interaction controls in the main text.

## A.1 Interface Map

Table A1. **The seven-stage Matrica workflow and the principal records and controls available at each stage.**

| Stage | Interface area | Principal record or control |
| --- | --- | --- |
| 1 | Chat & Define Topic | Topic-framing conversation and editable Research Profile |
| 2 | Matrix Initial | Literature-matrix schema and optional system-matrix schema |
| 3 | Explore & Search | Topic and system candidates, topic–system links, search queries, filters, and retrieved records |
| 4 | Select Paper | Screening criteria, inclusion and exclusion decisions, deferred records, decision actors, reasons, and citation searching |
| 5 | Matrix Table | Literature and optional system matrices, extraction metadata, source inspection, cell verification, and study appraisal |
| 6 | Synthesis & Gap | Themes, selected matrix dimensions, editable synthesis blocks, per-column gap analyses, an overall gap statement, and draft certainty assessments |
| 7 | Final Question | Final topic and research-question candidates, study-design selection, editable paper structures, and optional sample prose |

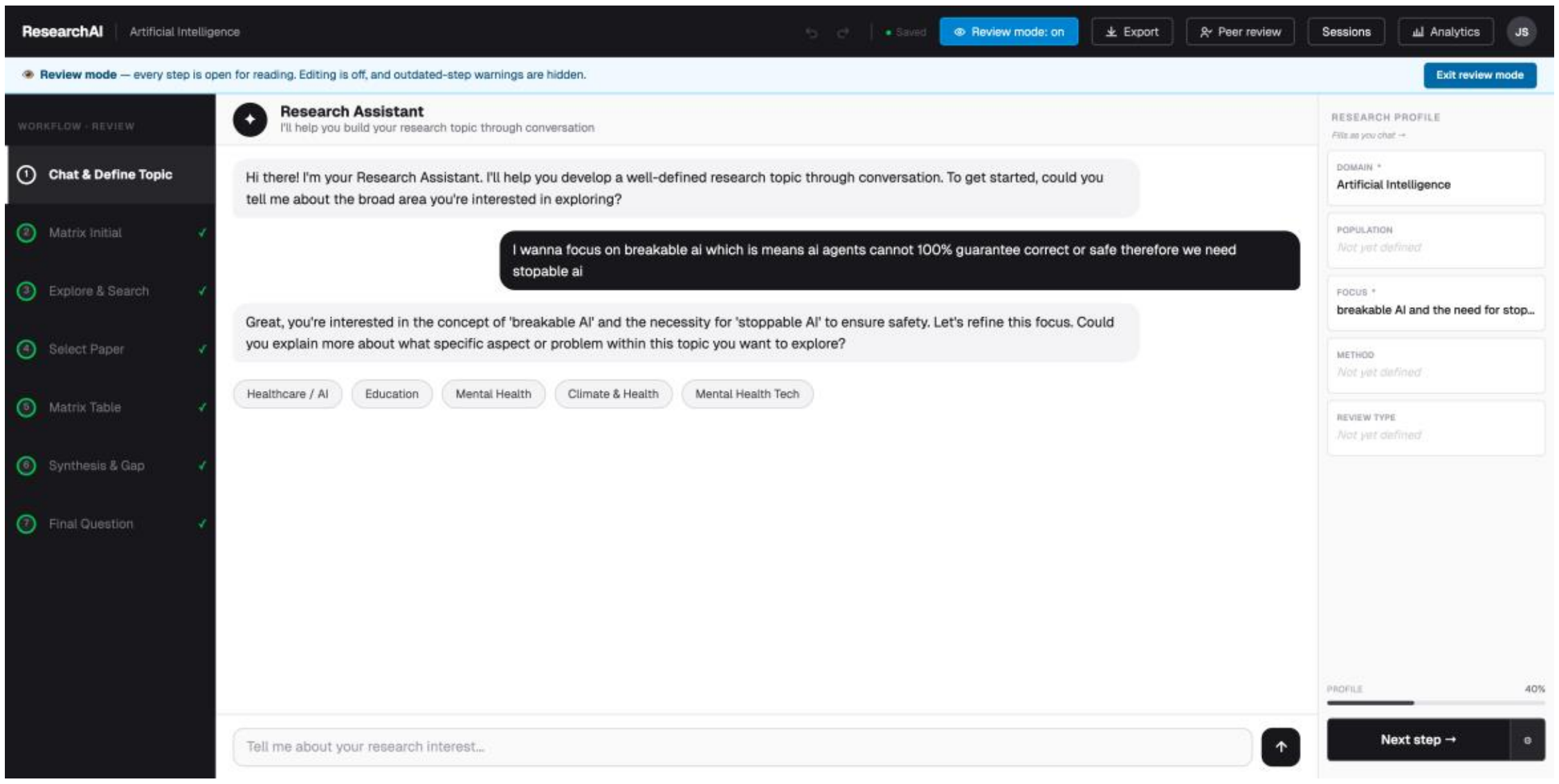

Figure A1. Research Profile and the seven-stage Matrica owner workspace, shown in read-only Review Mode.

# A.2 Structured Intent and Shared Workflow Shell

The opening workspace presents the Research Profile beside the topic-framing conversation. Seven-stage navigation keeps topic definition, schema design, search, screening, matrices, synthesis and gaps, and final research planning within one project. Review Mode allows these records to be read without editing the research artifacts.

Stage 3 supports topic exploration and optional system selection within a shared search workspace. Topic-related and system-related searches feed into the candidate-record pool used in Stage 4. The screening workspace presents candidate records, the retained review list, and protocol controls. Researchers can include, defer, or exclude records, with decision actors and screening reasons retained where recorded. Web-sourced records are labelled as grey literature.

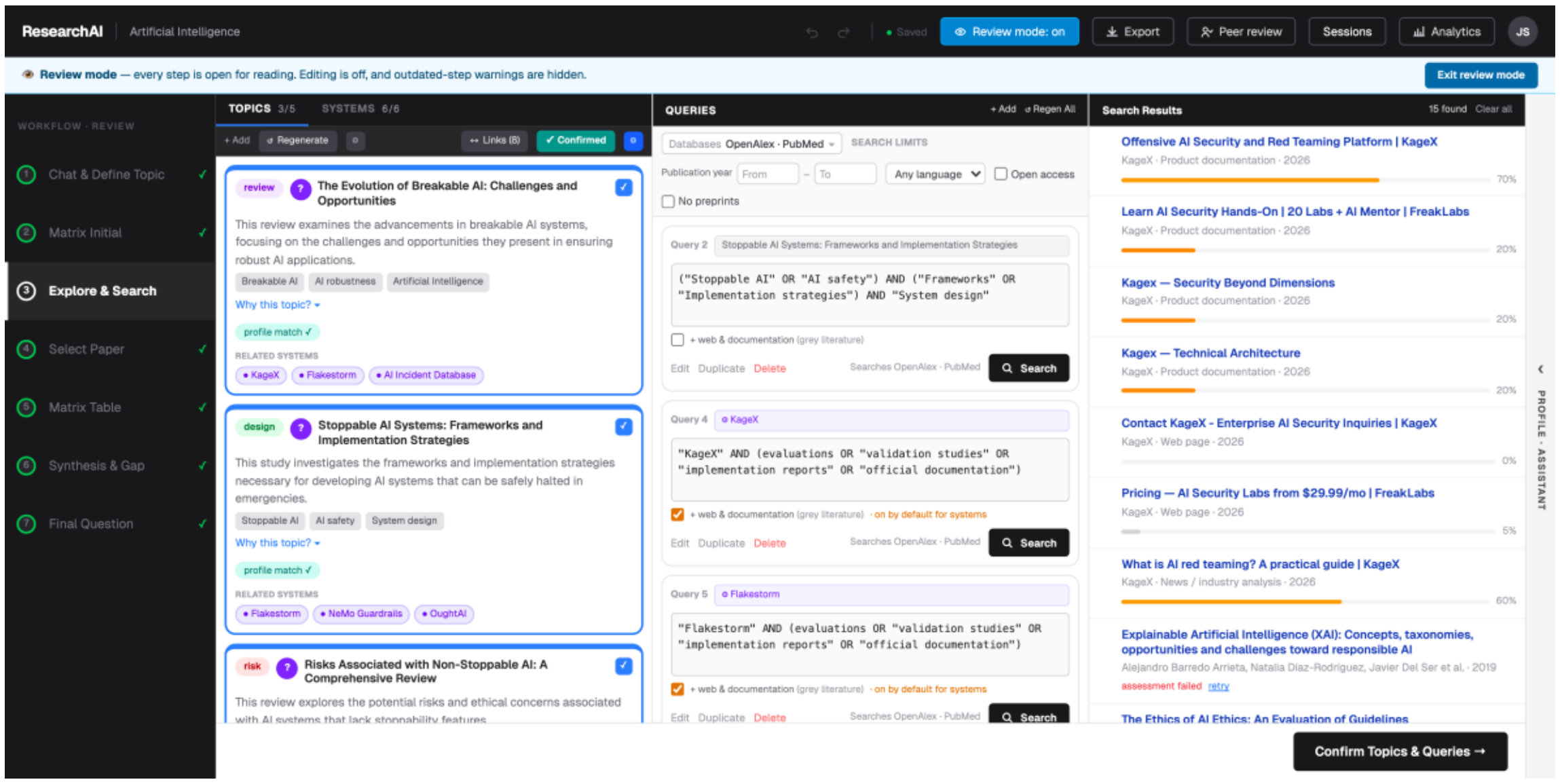

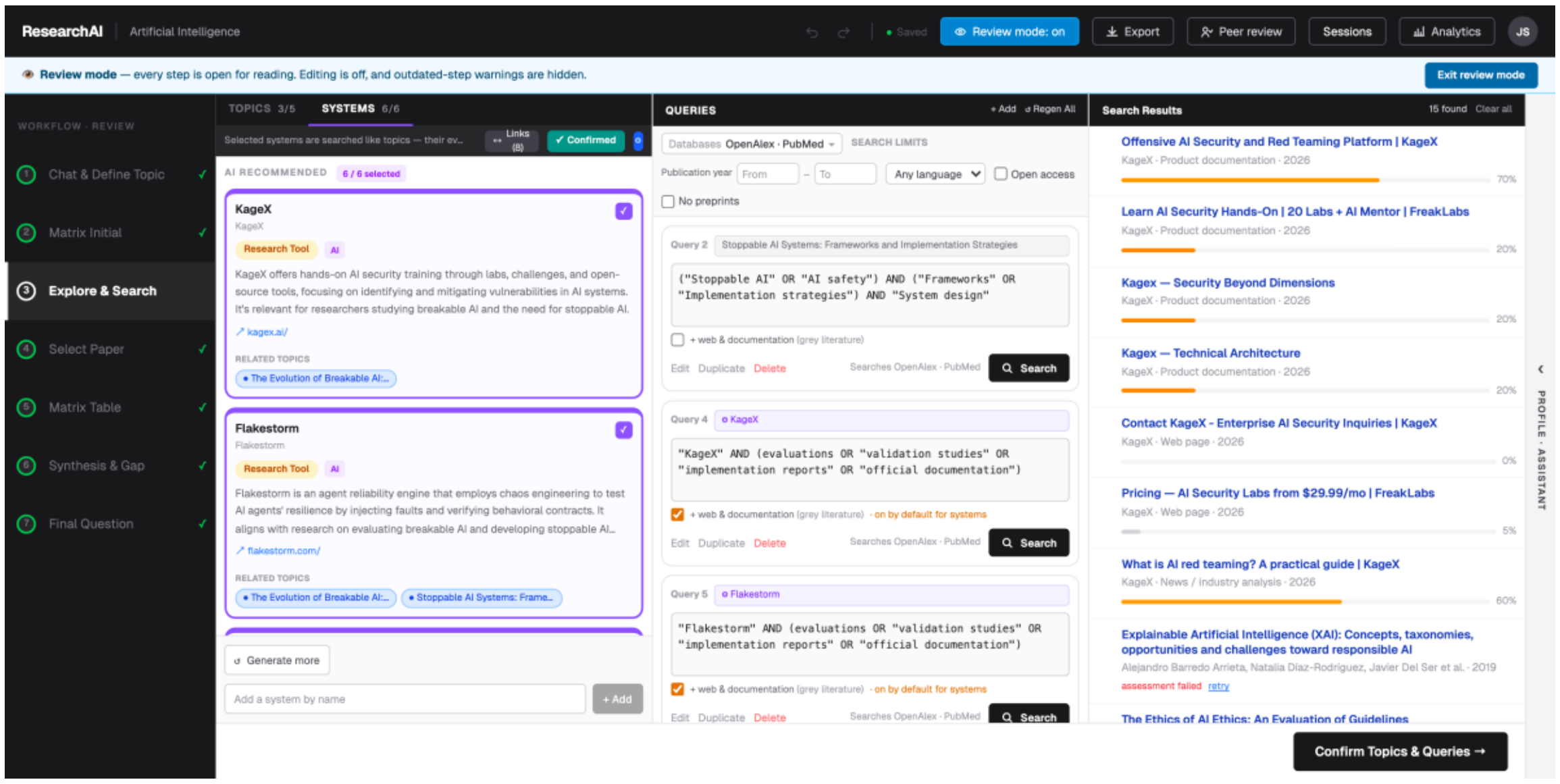

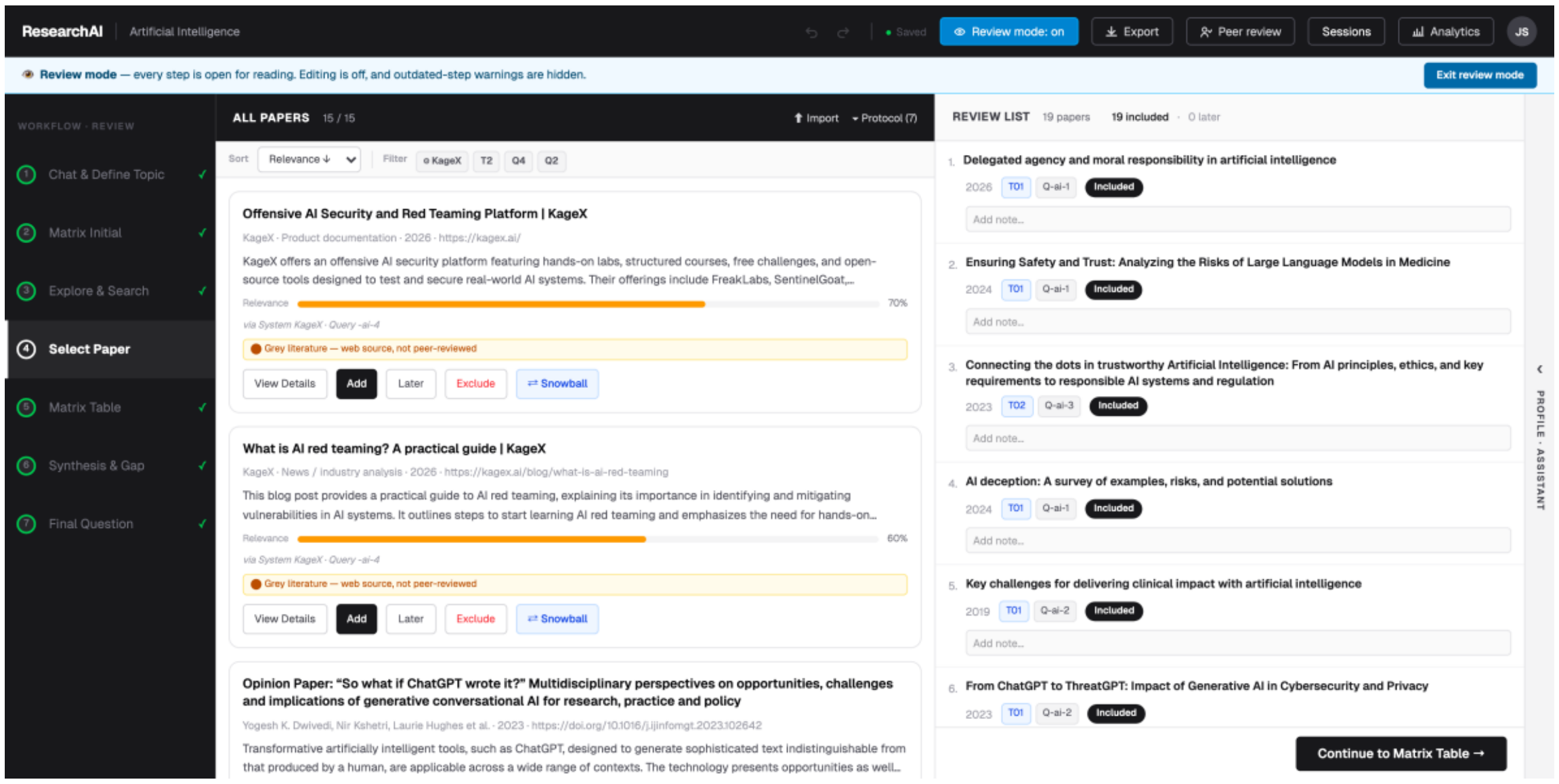

Figure A2. Search and screening workspaces: (a) topic exploration and query generation in Stage 3; (b) system selection and system-related searches in Stage 3; and (c) candidate-record screening and the retained review list in Stage 4. Web-sourced records are labelled as grey literature.

## A.3 Evidence Matrix and Inspection Controls

The literature matrix aligns records against researcher-defined columns and displays verification progress, evidence-access labels, and cell-level review controls. Stored quotations can be checked against retained source text, with matching passages highlighted and unmatched quotations flagged. A separate Ask AI why action requests an additional model explanation. Neither a matched quotation nor a confirmation count establishes the validity of the coded interpretation.

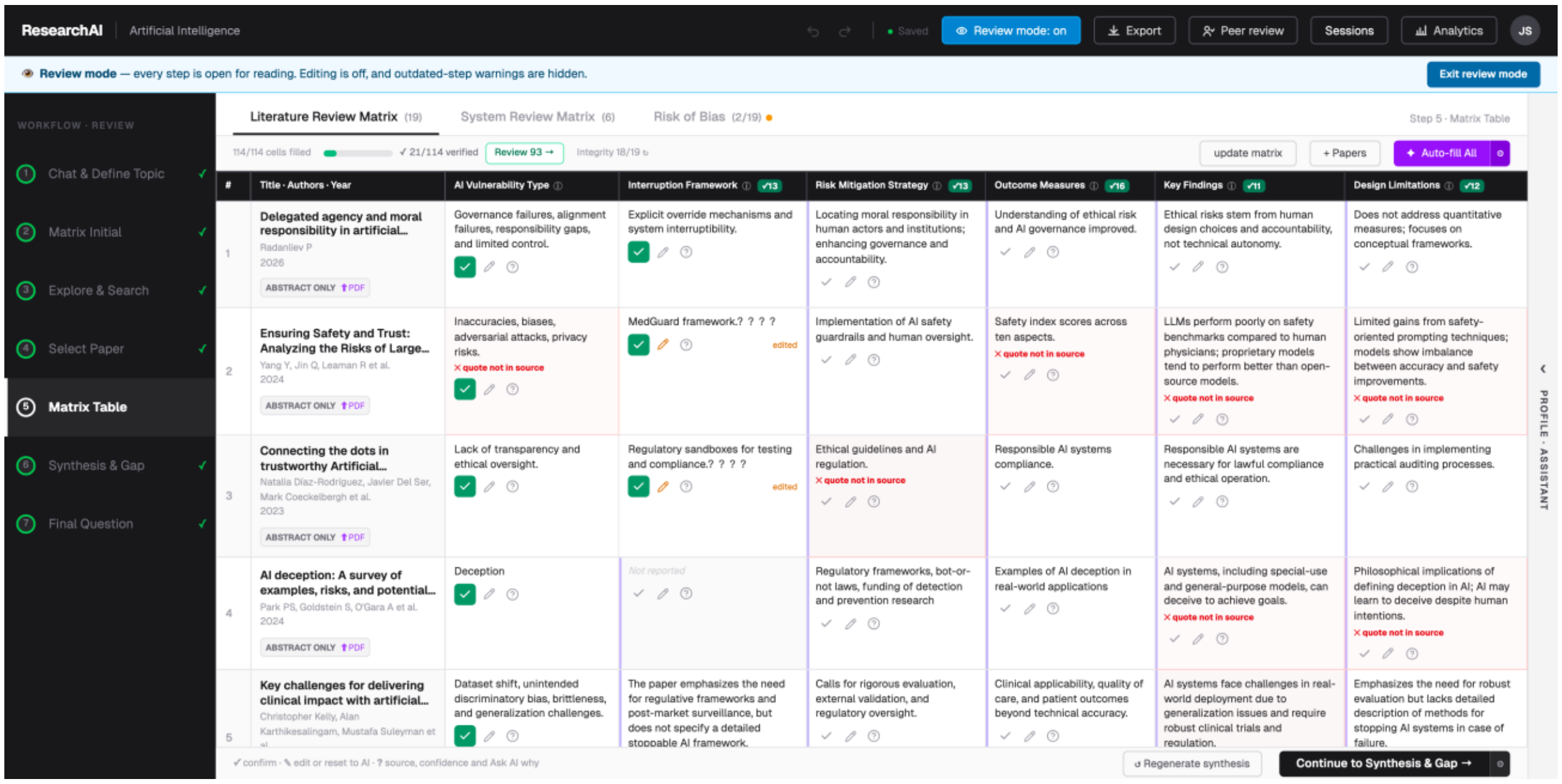

Figure A3. Literature-matrix views showing cell-level confirmation, editing and source-inspection controls, verification progress, evidence-access labels, and quotation-mismatch warnings.

The Stage 6 workspace presents synthesis themes alongside the evidence matrix. Selecting a theme highlights its associated matrix columns, while the researcher can revise the theme’s analytical blocks and develop candidate gap statements within the same stage.

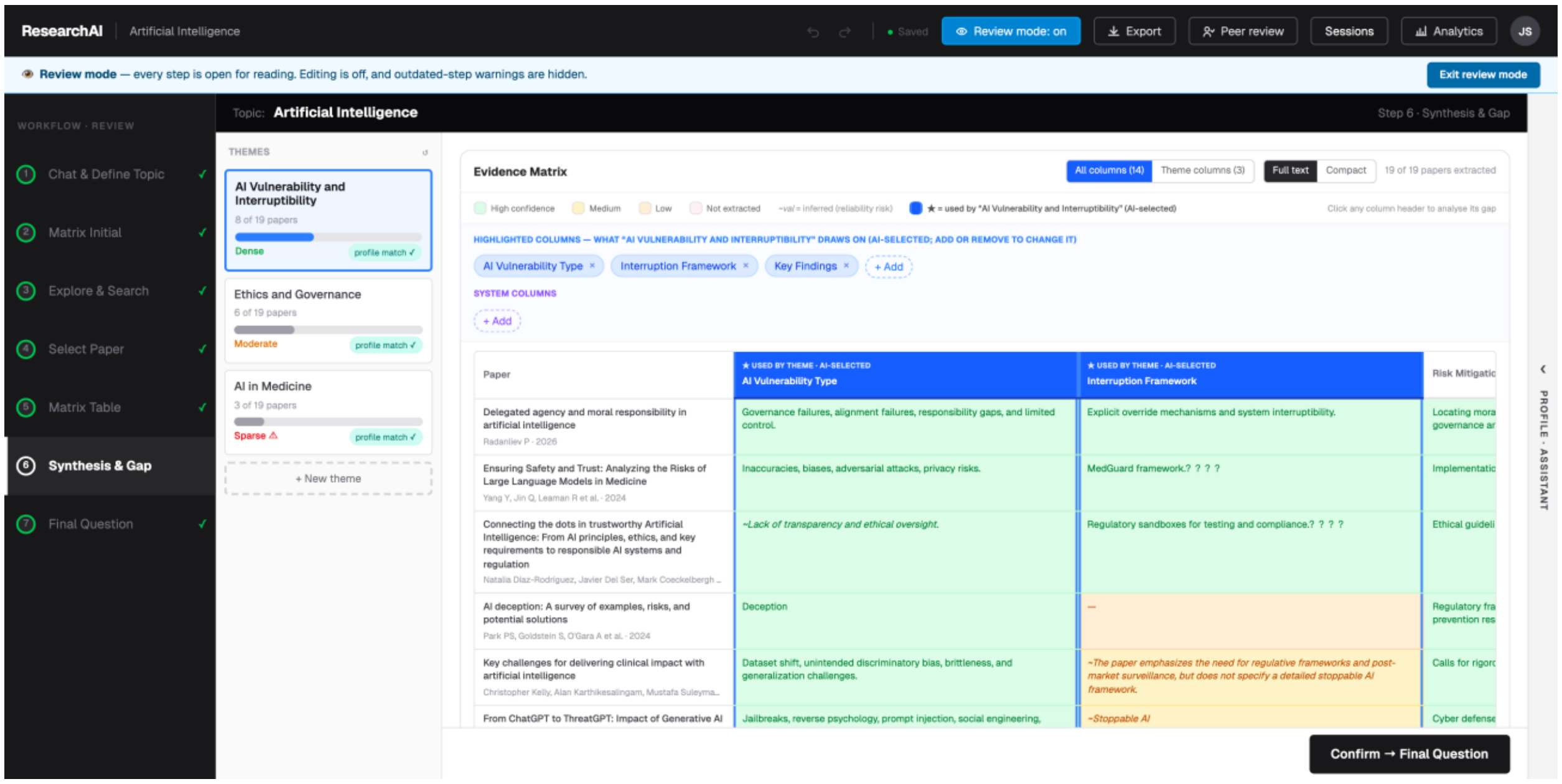

| Paper | ★ USED BY THEME · AI-SELECTED<br>AI Vulnerability Type | ★ USED BY THEME · AI-SELECTED<br>Interruption Framework | Risk Mitigatio |
| --- | --- | --- | --- |
| Delegated agency and moral responsibility in artificial intelligence<br>Radanliev P · 2026 | Governance failures, alignment failures, responsibility gaps, and limited control. | Explicit override mechanisms and system interruptibility. | Locating mora<br>governance ar |
| Ensuring Safety and Trust: Analyzing the Risks of Large Language Models in Medicine<br>Yang Y, Jin Q, Leaman R et al. · 2024 | Inaccuracies, biases, adversarial attacks, privacy risks. | MedGuard framework.? ? ? ? | Implementatio |
| Connecting the dots in trustworthy Artificial Intelligence: From AI principles, ethics, and key requirements to responsible AI systems and regulation<br>Natalia Díaz-Rodríguez, Javier Del Ser, Mark Coeckelbergh … | *~Lack of transparency and ethical oversight.* | Regulatory sandboxes for testing and compliance.? ? ? ? | Ethical guideli |
| AI deception: A survey of examples, risks, and potential solutions<br>Park PS, Goldstein S, O'Gara A et al. · 2024 | Deception | — | Regulatory fra<br>prevention res |
| Key challenges for delivering clinical impact with artificial intelligence<br>Christopher Kelly, Alan Karthikesalingam, Mustafa Suleyma… | Dataset shift, unintended discriminatory bias, brittleness, and generalization challenges. | *~The paper emphasizes the need for regulative frameworks and post-market surveillance, but does not specify a detailed stoppable AI framework.* | Calls for rigoro |
| From ChatGPT to ThreatGPT: Impact of Generative AI | Jailbreaks, reverse psychology, prompt injection, social engineering, | *~Stoppable AI* | Cyber defense |

Figure A4. Stage 6 Synthesis & Gap workspace showing theme selection and the associated dimensions in the shared evidence matrix.

## A.4 Final Research Outcomes

Stage 7 consolidates the final topic, research question, study design, and editable paper structure. Optional sample subsection prose draws on the recorded review context and remains subject to researcher checking. These outputs are downstream research proposals and drafts, not results of a completed study.

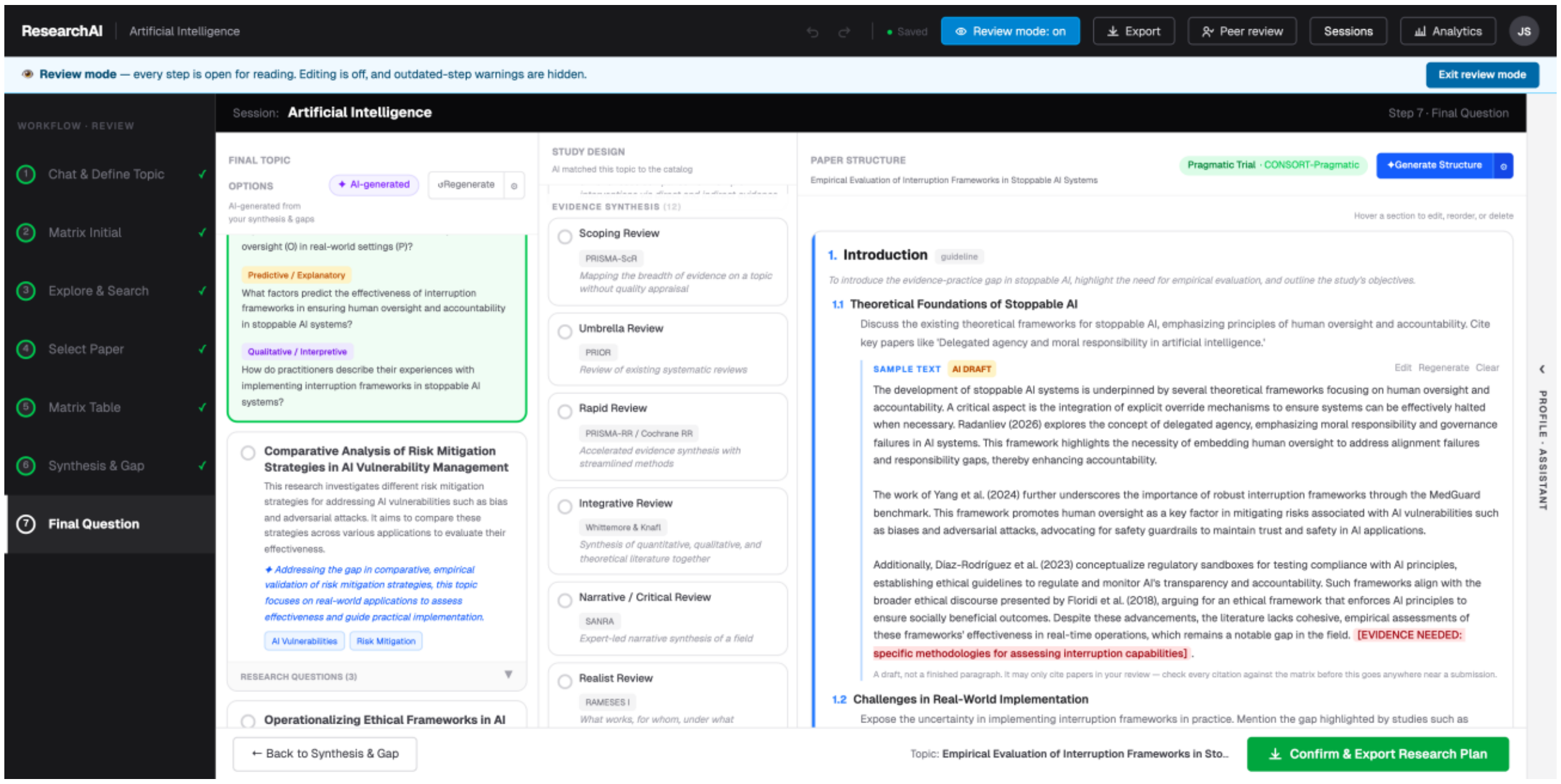

Figure A5. Stage 7 research-planning workspace with topic and question selection, study-design options, and an editable paper structure.

## A.5 Peer-Review Access

The owner side Peer review panel provides invitation and link-management controls for process review. A separate reviewer workspace supports comments on recorded artifacts and decisions without replacing the owner's choices. The invitation panel shows review-link creation and management rather than a completed review. The reviewer workspace uses the same seven-stage organisation as the owner workflow and presents recorded artifacts and selected decisions for inspection.

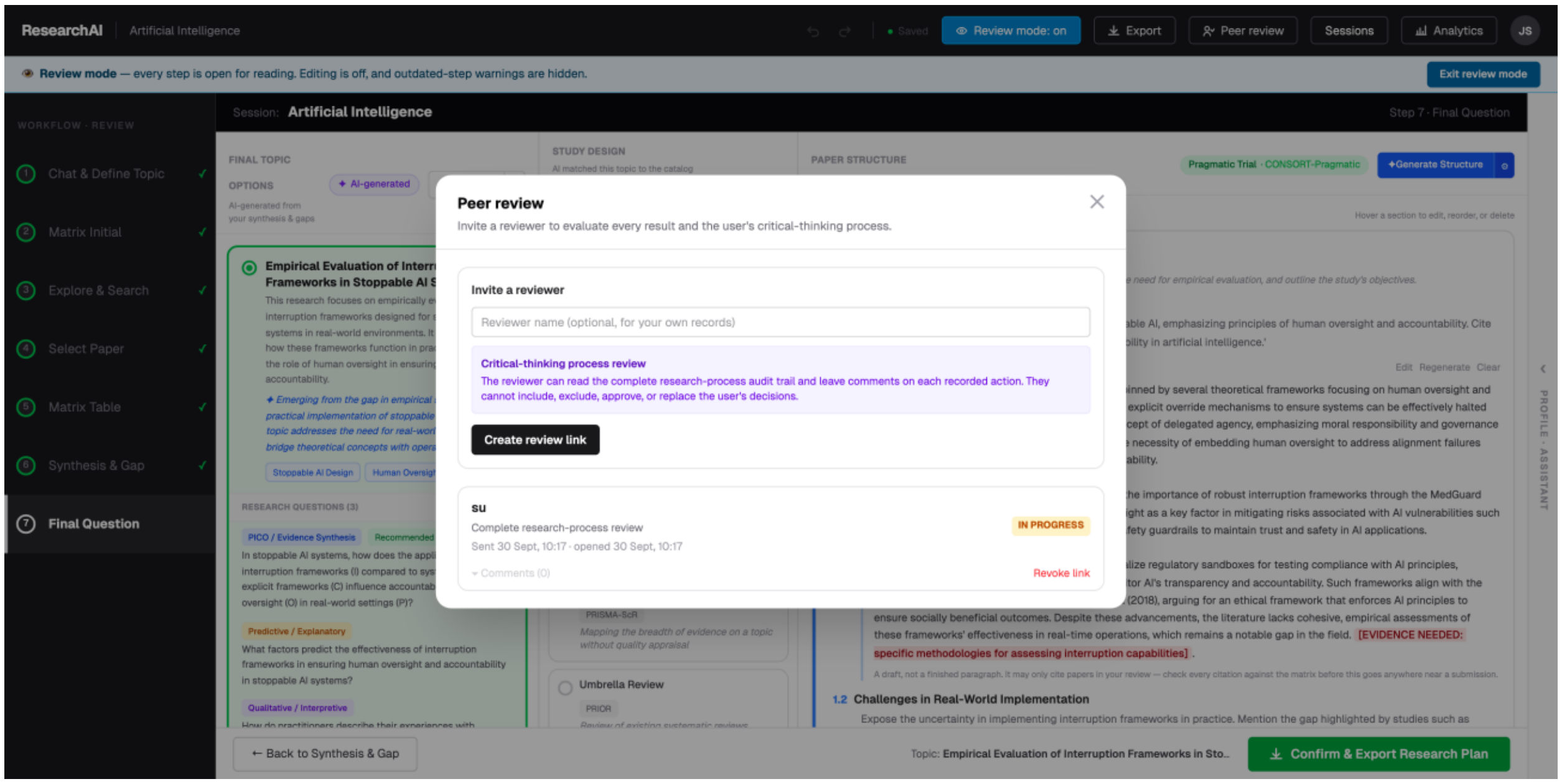

Figure A6. Owner-side controls for inviting a process reviewer and managing review access.

*Source note: Screenshots are from the Matrica project interface supplied with the project materials and show illustrative interface states available at the time captured.*